%% file: main.tex
\documentclass{article}

\usepackage[preprint, nonatbib]{neurips_2026}

\usepackage[utf8]{inputenc} % allow utf-8 input
\usepackage[T1]{fontenc}    % use 8-bit T1 fonts
\usepackage{hyperref}       % hyperlinks
\usepackage{url}            % simple URL typesetting
\usepackage{booktabs}       % professional-quality tables
\usepackage{amsfonts}       % blackboard math symbols
\usepackage{nicefrac}       % compact symbols for 1/2, etc.
\usepackage{microtype}      % microtypography
\usepackage{xcolor}         % colors

\usepackage{graphicx}
\usepackage{amsmath}
\usepackage{wrapfig}
\usepackage{subcaption}
\usepackage{multirow}

\title{Student Anchoring for Few-Step Distillation of Unified Masked Diffusion Models}

\author{%
  Chaoyang Wang$^{1}$\quad
  Boci Peng$^{1}$\quad
  Yun Zhu$^{2}$\quad
  Yunhai Tong$^{1}$\\
  $^{1}$Peking University \qquad
  $^{2}$Zhejiang University\\
  \texttt{cywang@stu.pku.edu.cn} \\
}

\begin{document}

\maketitle

\input{sec/0_abstract}    
\input{sec/1_intro}
\input{sec/2_related_work}
\input{sec/3_method}
\input{sec/4_exp}

\input{sec/5_conclusion}

{
    \small
    \bibliographystyle{ieee_fullname}
    \bibliography{refbib}
}

\end{document}

%% file: sec/0_abstract.tex
\begin{abstract}
Unified masked diffusion models support diverse multimodal tasks through a shared network, but their iterative sampling makes efficient inference challenging.
Few-step distillation based on student-induced statistics commonly trains a separate full-parameter estimator, adding substantial optimization overhead.
We propose \textbf{Student Anchoring}, which couples few-step generation with lightweight estimation of the student's own statistics.
The auxiliary estimator uses the evolving student as its reference and learns a lightweight adaptation to track these statistics.
This design avoids independently optimizing a second full-parameter network, reducing the trainable parameters, optimizer state, and memory required for statistics estimation.
Experiments demonstrate the effectiveness of our Student Anchoring for few-step unified distillation while reducing training costs.
We also observe asymmetric cross-task transfer between image generation and visual understanding during distillation.
These results support student-based statistical estimation for efficient unified distillation and highlight the importance of evaluating capability transfer across shared tasks.
\end{abstract}

%% file: sec/1_intro.tex
\section{Introduction}

\begin{wrapfigure}{R}{0.45\textwidth}
\centering
\includegraphics[width=0.9\linewidth]{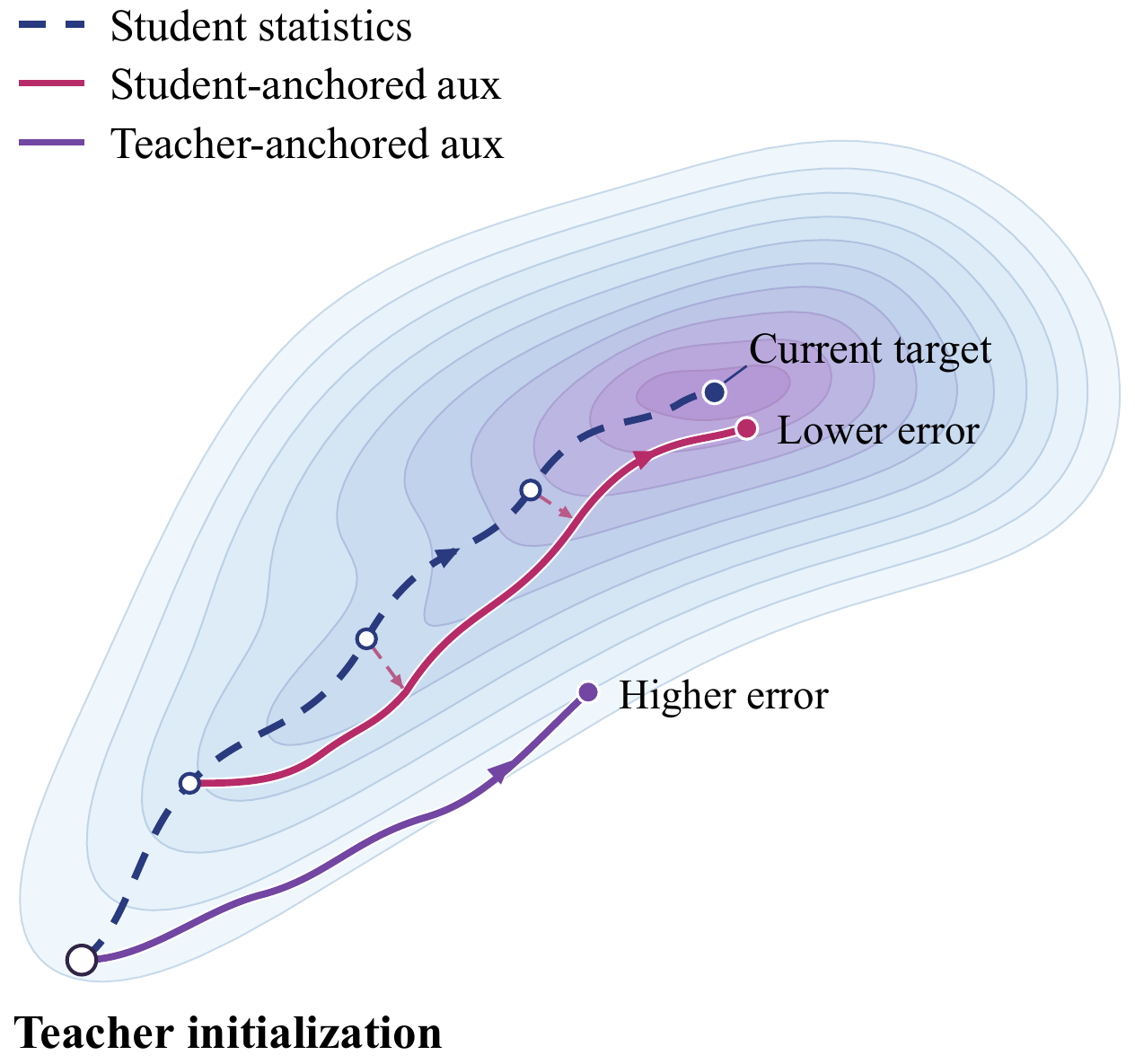}
\caption{\textbf{Fixed teacher anchor vs.\ evolving student anchor.}
As distillation proceeds from the teacher initialization, the \protect\textcolor[HTML]{377EB8}{student's statistics} evolve along the dashed curve.
The \protect\textcolor[HTML]{8064A2}{teacher-anchored auxiliary} estimates these shifting statistics from a fixed reference.
In contrast, the \protect\textcolor[HTML]{C43C8C}{student-anchored auxiliary} continuously refreshes its reference from the evolving student, staying closely aligned with the moving target.}
\label{fig:teaser}
\end{wrapfigure}

Unified masked diffusion models support diverse multimodal tasks through a shared denoising network~\cite{swerdlow2025unified, shi2025muddit, xin2025lumina}.
Although they predict many tokens in parallel, generating high-quality outputs still requires repeated refinement.
Distillation offers a route to fewer sampling steps and faster inference~\cite{salimans2022progressive, song2023consistency}.
For unified models, however, acceleration must preserve multiple capabilities that depend on the same parameters.
Training on one task can affect performance on another, making capability retention central to unified distillation.

Distribution-matching approaches train a student to match the teacher's output distribution rather than its sampling trajectories~\cite{yin2024one}.
The teacher provides target statistics, while a learned auxiliary estimator tracks the statistics induced by the student.
Training a separate full-parameter estimator, as in D-MMD~\cite{hoogeboom2026beyond}, adds substantial optimization overhead.
A lightweight estimator anchored at the frozen teacher reduces this overhead, but its reference remains fixed as the student evolves.
The estimation task must therefore accommodate the changing student statistics through adaptation alone.
This raises a simple question: can the student's own evolving representations provide a more suitable reference for lightweight statistics estimation?

We propose \textbf{Student Anchoring}, which couples few-step generation with lightweight estimation of student-induced statistics. As shown in Figure~\ref{fig:teaser},
the auxiliary estimator uses the student as a stop-gradient reference and learns a lightweight adaptation for estimation.
As distillation proceeds, the reference is refreshed from the student, allowing the estimator to track the changing target as representations evolve.
The resulting estimates guide the student together with the teacher's predictions.
This design avoids independently optimizing a second full-parameter network, reducing the trainable parameters and optimizer state devoted to statistics estimation.

We evaluate Student Anchoring on Muddit~\cite{shi2025muddit} using D-MMD.
Our four-step student outperforms distillation with an independently trained full-parameter estimator in both image generation and visual understanding.
Compared with the full-parameter estimator, Student Anchoring reduces trainable auxiliary parameters and peak GPU memory.

We also observe asymmetric transfer between image generation and visual understanding.
On Muddit, generation-only distillation improves understanding relative to the undistilled four-step model, whereas image-to-text-only distillation degrades generation.
These results highlight the importance of evaluating both capabilities when accelerating a shared multimodal model.

Our contributions are threefold:
\textbf{1)} We propose Student Anchoring, which uses lightweight adaptation of a student-following reference to estimate student-induced statistics for few-step distillation.
\textbf{2)} We demonstrate effective distillation on Muddit, with reduced statistics-estimation overhead and measured training-cost savings.
\textbf{3)} We characterize asymmetric transfer between image generation and visual understanding during distillation.

%% file: sec/2_related_work.tex
\section{Related Work}
\label{sec:related_work}

\subsection{Few-Step Distillation of Diffusion Models}

Accelerating diffusion sampling via distillation has taken several forms. Trajectory-based methods shorten the sampling path: progressive distillation repeatedly halves the steps~\cite {salimans2022progressive}, rectified-flow methods straighten the trajectory~\cite{liu2023instaflow}, and consistency models regress any point on the trajectory to its endpoint~\cite{song2023consistency, luo2023latent, lu2024simplifying}. Distribution-matching methods instead align the student's sample distribution with the teacher's, which requires a critic to estimate the score of the student's own samples: Diff-Instruct~\cite{luo2023diff}, DMD~\cite{yin2024one, yin2024improved}, SiD~\cite{zhou2024score, zhou2024long}, and TDM~\cite{luo2025learning} follow this recipe. At the same time, adversarial variants add a discriminator~\cite{sauer2024adversarial, sauer2024fast}. In these methods, the critic is either a full trainable copy of the network~\cite{yin2024improved} or, following variational score distillation~\cite{wang2023prolificdreamer}, a low-rank adapter~\cite{hu2022lora} attached to the frozen teacher.

Distillation of discrete diffusion~\cite{austin2021structured, campbell2022continuous, lou2023discrete, sahoo2024simple, shi2024simplified,wang2026one} is more recent. Self-distillation through time~\cite{deschenaux2024beyond} and dimensional-correlation distillation~\cite{hayakawa2024distillation} compress teacher steps directly; ReDi~\cite{yoo2025redi} rectifies discrete flows; fast solvers reduce steps without training~\cite{ren2025fast, besnier2025halton}. Closest to us, the distribution-matching recipe has been transferred to token space: Di[M]O~\cite{zhu2025di, zhu2025soft} matches one-step students through an auxiliary model, and D-MMD~\cite{hoogeboom2026beyond} generalizes this to few-step moment matching, recovering Di[M]O as its one-step special case. 
Our focus is on the reference used for lightweight statistics estimation.
Rather than anchoring the auxiliary at the frozen teacher, we use the evolving student as its reference and examine the effects on generation, understanding, and training cost.

\subsection{Unified Multimodal Generative Models}

Unifying generation and understanding in one network has followed four broad routes. Fully autoregressive models tokenize both modalities and decode sequentially~\cite{team2024chameleon, wang2024emu3, liu2025world, chen2025janus}, achieving strong quality at the cost of slow token-by-token inference. Hybrid designs pair an autoregressive language backbone with a diffusion image head~\cite{zhou2025transfusion, xie2025show, deng2025emerging, ge2024seed}, or mix discrete text diffusion with continuous image diffusion~\cite{li2024dual}, trading architectural unity for per-modality strength. Fully discrete diffusion models close this gap: a single masked denoiser over a shared token vocabulary generates both modalities in parallel~\cite{swerdlow2025unified}, with recent systems scaling the recipe through language-diffusion backbones~\cite{nie2026large, yang2026mmada, xin2025lumina} or through a strong visual prior with a lightweight text decoder~\cite{bai2024meissonic, shi2025muddit}. 

Accelerating unified models is nascent.
Show-o Turbo~\cite{xu2025show} applies consistency-style distillation jointly to image and text trajectories of Show-o, and Hyper-Bagel~\cite{lu2025hyper} accelerates a unified generator with separate per-task acceleration modules.
Our work instead studies auxiliary statistics estimation within distribution-matching distillation.
We investigate how the anchor choice affects lightweight estimation in unified models and examine cross-task transfer under different distillation task compositions.

%% file: sec/3_method.tex
\section{Method}
\label{sec:method}

\subsection{Preliminaries: Unified Masked Diffusion}

A unified masked discrete diffusion model uses a shared denoising backbone for text-to-image and image-to-text generation~\cite{swerdlow2025unified, shi2025muddit}.
Let $x_0=(x_0^1,\dots,x_0^L)$ denote the target image or text tokens and $c$ the observed condition.
For text-to-image generation, $c$ is a text prompt. For image-to-text generation, $c$ contains the input image and, when applicable, a question or instruction. The clean-token vocabulary $\mathcal{X}$ depends on the target modality.

The forward process independently replaces each target token with an absorbing mask token $\mathrm{[M]}$, leaving the condition $c$ fixed~\cite{austin2021structured, lou2023discrete, sahoo2024simple, shi2024simplified}.
The survival probability $\alpha_t$ decreases from $\alpha_0=1$ to $\alpha_1=0$.
Using one-hot representations for the tokens, the forward marginal is
\begin{equation}
q(x_t^i\mid x_0^i)=\mathrm{Cat}\big(x_t^i\mid\alpha_t x_0^i+(1-\alpha_t)\mathrm{[M]}\big).
\label{eq:forward}
\end{equation}
The denoiser predicts a distribution $p_\phi(x_0^i\mid x_t,c,t)$ over clean tokens at each masked position.
The continuous-time negative ELBO is~\cite{sahoo2024simple, shi2024simplified}
\begin{equation}
    \mathcal{L}_{\mathrm{NELBO}}
    = \int_0^1 \frac{\alpha_t'}{1-\alpha_t}\,
    \mathbb{E}\Bigg[
    \sum_{i:\,x_t^i=\mathrm{[M]}}
    \log p_\phi(x_0^i\mid x_t,c,t)
    \Bigg]\,dt,
    \label{eq:nelbo}
    \end{equation}
where $\alpha_t'=d\alpha_t/dt$ and the expectation is over $(x_0,c)\sim p_{\mathrm{data}}$ and $x_t\sim q(\cdot\mid x_0)$.

Sampling starts from an all-mask target sequence and progressively reveals tokens along a grid $1=t_k>\dots>t_0=0$.
Let $\pi_\theta^i=p_\theta(x_0^i=\cdot\mid x_t,c,t)$ denote the denoiser's clean-token prediction at position $i$.
The reverse transition from $t$ to $s<t$ substitutes this prediction into the analytic posterior at each masked position,
\begin{equation}
p_\theta(x_s^i\mid x_t,c)=\mathrm{Cat}\!\left(x_s^i\mid\frac{(1-\alpha_s)\mathrm{[M]}+(\alpha_s-\alpha_t)\pi_\theta^i}{1-\alpha_t}\right).
\label{eq:reverse}
\end{equation}
Revealed tokens remain unchanged.
When reveal decisions and token draws are independent across positions given $x_t$ and $c$, the transition factorizes as
\begin{equation}
p_\theta(x_s\mid x_t,c)=\prod_i p_\theta(x_s^i\mid x_t,c).
\label{eq:factorized}
\end{equation}
Our sampler selects a fixed number of masked positions at each step, coupling reveal decisions across positions.
With a linear reveal schedule on a uniform $k$-step grid, it reveals approximately $L/k$ tokens per step.
Fewer steps require sampling more tokens in parallel, limiting the model's ability to capture dependencies among tokens revealed in the same step~\cite{hayakawa2024distillation}.

\begin{figure*}[t]
    \centering
    \includegraphics[width=1.0\textwidth]{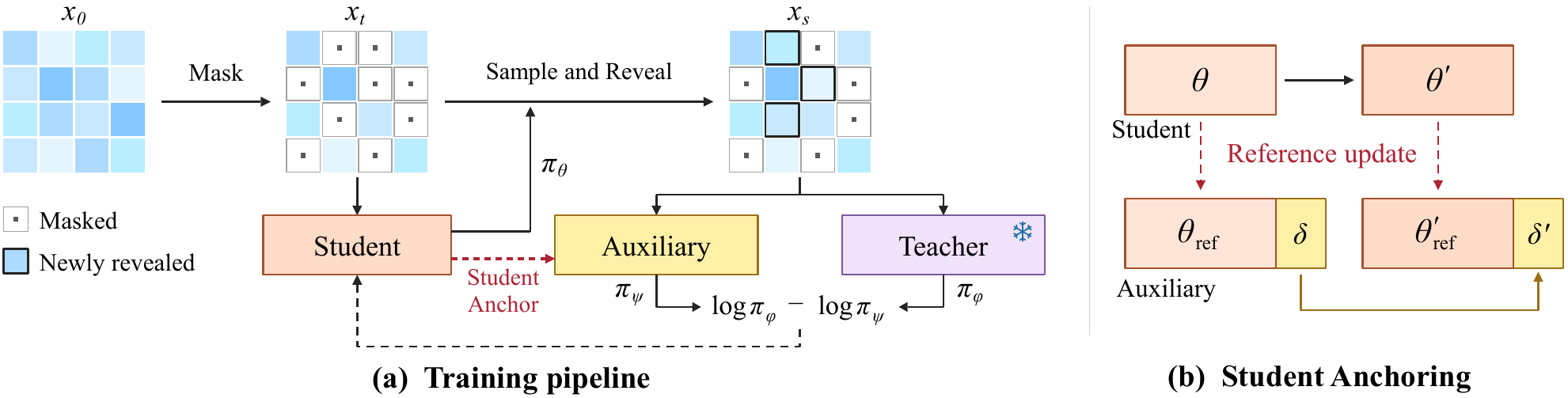}
    \caption{\textbf{Training with Student Anchoring.}
    (a) The student samples a partially revealed state $x_s$ from the masked state $x_t$.
    The frozen teacher and the auxiliary predict token probabilities at $x_s$, and their log-probability difference guides the student update.
    (b) The auxiliary refreshes its stop-gradient reference $\theta_{\mathrm{ref}}$ from the updated student.
    A separate auxiliary update optimizes $\delta$ to estimate student-induced statistics.}
    \label{fig:method}
\end{figure*}

\subsection{Student Anchoring}
\label{sec:student_anchoring}

As shown in Figure~\ref{fig:method}, we use D-MMD~\cite{hoogeboom2026beyond} to distill a unified student $p_\theta$ from a frozen teacher $p_\phi$.
The auxiliary predictor $p_\psi$ estimates clean-token statistics at partially revealed states reached by the student's reverse transitions.
Because these statistics depend on the evolving student, Student Anchoring uses the student itself as the auxiliary's reference and learns a lightweight adaptation for the estimation task.

Let $\theta_{\mathrm{ref}}$ denote the reference denoiser parameters that track the student's evolving weights $\theta$, and let $\delta$ denote the trainable adaptation parameters.
The auxiliary denoiser is parameterized as
\begin{equation}
\psi_{\mathrm{den}}=\big(\mathrm{sg}[\theta_{\mathrm{ref}}],\,\delta\big),
\label{eq:anchor}
\end{equation}
where $\mathrm{sg}[\cdot]$ denotes stop-gradient.
We implement the adaptation with low-rank updates~\cite{hu2022lora} to a set of attention projections $\mathcal{S}$.
For each adapted projection, the effective weight is
\begin{equation}
W_{\mathrm{est}}=\mathrm{sg}[W_{\mathrm{ref}}]+\gamma BA,
\label{eq:statistics_lora}
\end{equation}
where $A\in\mathbb{R}^{r\times d_{\mathrm{in}}}$ and $B\in\mathbb{R}^{d_{\mathrm{out}}\times r}$ are rank-$r$ factors, $\gamma$ is the scaling coefficient, and $\delta=\{(A_\ell,B_\ell)\}_{\ell\in\mathcal{S}}$.

After each student update, we refresh the reference from the student while retaining the learned adaptation parameters.
The reference therefore evolves with the generator, allowing the auxiliary to estimate changing student statistics from a student-derived representation.
For a fully fine-tuned student, the reference follows the student denoiser weights.
For an adapter-tuned student, it consists of the shared frozen backbone and a frozen copy of the student's adapter.

During each auxiliary update, the reference is held fixed and only $\delta$ is optimized.
This separates reference tracking from statistics adaptation and avoids independently optimizing a second full-parameter denoiser, reducing trainable parameters and optimizer state.

\subsection{Distillation Objectives and Training}
\label{sec:distillation_training}

\noindent\textbf{Local training transition.} Given a clean target $x_0$ and condition $c$, we use the linear masking schedule $\alpha_t=1-t$.
For a target budget of $k$ sampling steps, we draw $s\sim\mathcal{U}(0,1)$ and $\Delta t\sim\mathcal{U}(0,1/k)$, and set $t=\min(1,s+\Delta t)$ with endpoint clipping for numerical stability.
We mask the target tokens to obtain $x_t\sim q(\cdot\mid x_0)$ and draw a Gaussian noise vector $\epsilon\sim\mathcal{N}(0,I)$.
The student predicts $\pi_\theta^i=p_\theta(x_0^i=\cdot\mid x_t,c,t,\epsilon)$ at position $i$.
To construct $x_s$, we keep visible tokens fixed and independently reveal each masked target position with probability $1-s/t$, drawing its value from the detached prediction $\mathrm{sg}[\pi_\theta^i]$.
Each training update uses this single reverse transition.

\noindent\textbf{Auxiliary update.} The teacher and auxiliary both predict clean-token probabilities at the partially revealed state $x_s$,
\begin{equation}
\begin{aligned}
\pi_\phi^i &= p_\phi(x_0^i=\cdot\mid x_s,c,s),\\
\pi_\psi^i &= p_\psi(x_0^i=\cdot\mid x_s,c,s,\epsilon).
\end{aligned}
\label{eq:statistics_predictions}
\end{equation}
The auxiliary receives the same noise vector $\epsilon$ as the student.
Let $\mathcal{M}_s$ denote the target positions that remain masked in $x_s$, and let $N$ denote the prediction-canvas length used for loss normalization.
With $\mathrm{CE}(a,b)=-\sum_{v\in\mathcal{X}}a(v)\log b(v)$, the auxiliary objective is~\cite{hoogeboom2026beyond}
\begin{equation}
    \mathcal{L}_{\mathrm{stat}}
    = \mathbb{E}\Bigg[
    \frac{1}{sN}\sum_{i\in\mathcal{M}_s}
    \Big(
    \mathrm{CE}(\mathrm{sg}[\pi_\theta^i],\pi_\psi^i)
    +\lambda\,\mathrm{CE}(\mathrm{sg}[\pi_\phi^i],\pi_\psi^i)
    \Big)\Bigg].
    \label{eq:aux}
    \end{equation}
The first term fits the student's soft targets at $x_t$ using the auxiliary prediction at $x_s$. The weight $\lambda$ controls the optional teacher regularizer.

\noindent\textbf{Student update.} Let $d^i=\mathrm{sg}[\log\pi_\phi^i-\log\pi_\psi^i]$ be the detached vector of teacher--auxiliary log-probability differences at position $i$.
The student objective weights this difference by its predicted token probabilities,
\begin{equation}
\mathcal{L}_{\mathrm{gen}}(\theta)
= -\mathbb{E}\Bigg[\frac{1}{sN}\sum_{i\in\mathcal{M}_s}
\big\langle\pi_\theta^i,d^i\big\rangle\Bigg].
\label{eq:gen}
\end{equation}
Gradients flow through the student probabilities at $x_t$, with the sampled transition and the predictions at $x_s$ held fixed.
Both expectations are over the training data, sampled times, Gaussian noise, and local transition.

\noindent\textbf{Joint training and inference.}
We alternate student and auxiliary updates on fresh minibatches, sampling a task for each minibatch.
We refresh the auxiliary reference after each student update, as described in Section~\ref{sec:student_anchoring}.
At inference, only the student generates the target sequence from a fully masked state in $k$ unmasking steps.

%% file: sec/4_exp.tex
\section{Experiments}
\label{sec:exp}

\subsection{Experimental Setup}

\noindent \textbf{Model and Adaptation.}
We evaluate Student Anchoring on Muddit~\cite{shi2025muddit}, a unified masked diffusion model supporting both image generation and visual understanding over a shared backbone.
The student is initialized from the pretrained teacher and trained on all denoiser parameters, while the teacher, image tokenizer, and text encoder remain frozen.
The statistics-estimation branch uses low-rank adaptation~\cite{hu2022lora} with rank $64$.
Unless stated otherwise, inference uses $k=4$ sampling steps for both tasks.

\noindent \textbf{Training and Evaluation.}
We distill on image--caption pairs from LAION-Aesthetics~\cite{schuhmann2022laion} using AdamW with a learning rate of $1\times10^{-5}$.
Losses are computed over target positions that remain masked after the local transition.
For image-to-text, the visible question prefix is excluded from the loss.
We evaluate image generation on GenEval~\cite{ghosh2023geneval} and visual understanding on MME~\cite{fu2026mme}, comparing against published baselines and the undistilled four-step Muddit baseline across our main experiments and ablations.

\begin{table*}[t]
\caption{Main results on image generation and visual understanding.
SA denotes Student Anchoring.
Baseline results are taken from Muddit~\cite{shi2025muddit}.}
\label{tab:main}
\centering
\small
\begin{tabular}{l c ccccccc c}
\toprule
& & \multicolumn{7}{c}{GenEval $\uparrow$}
& \multirow{2}{*}{MME $\uparrow$} \\
\cmidrule(lr){3-9}
Model & Params & Overall & Single & Two & Count. & Colors & Pos. & Attr. & \\
\midrule
\multicolumn{10}{l}{\textit{Generation only}} \\
PixArt-$\alpha$~\cite{chen2024pixart}  & 0.6B & 0.48 & 0.98 & 0.50 & 0.44 & 0.80 & 0.08 & 0.07 & -- \\
SD 2.1~\cite{rombach2022high}          & 0.9B & 0.50 & 0.98 & 0.51 & 0.44 & 0.85 & 0.07 & 0.17 & -- \\
DALL-E 2~\cite{ramesh2022hierarchical} & 6.5B & 0.52 & 0.94 & 0.66 & 0.49 & 0.77 & 0.10 & 0.19 & -- \\
SDXL~\cite{podell2023sdxl}             & 2.6B & 0.55 & 0.98 & 0.74 & 0.39 & 0.85 & 0.15 & 0.23 & -- \\
DALL-E 3~\cite{betker2023improving}    & --   & 0.67 & 0.96 & 0.87 & 0.47 & 0.83 & 0.43 & 0.45 & -- \\
SD 3~\cite{esser2024scaling}           & 2B   & 0.62 & 0.98 & 0.74 & 0.63 & 0.67 & 0.34 & 0.36 & -- \\
Monetico~\cite{bai2024meissonic}       & 1B   & 0.44 & 0.92 & 0.48 & 0.26 & 0.78 & 0.06 & 0.13 & -- \\
Meissonic~\cite{bai2024meissonic}      & 1B   & 0.54 & 0.99 & 0.66 & 0.42 & 0.86 & 0.10 & 0.22 & -- \\
\midrule
\multicolumn{10}{l}{\textit{Understanding only}} \\
InternVL-2.0~\cite{chen2024expanding} & 8B  & -- & -- & -- & -- & -- & -- & -- & 1648.1 \\
LLaVA-Next~\cite{liu2024llavanext}    & 13B & -- & -- & -- & -- & -- & -- & -- & 1575.0 \\
BLIP-2~\cite{li2023blip}             & 13B & -- & -- & -- & -- & -- & -- & -- & 1293.8 \\
Qwen-VL-Chat~\cite{bai2023versatile}  & 7B  & -- & -- & -- & -- & -- & -- & -- & 1487.5 \\
\midrule
\multicolumn{10}{l}{\textit{Unified}} \\
LWM~\cite{liu2025world}               & 7B   & 0.47 & 0.93 & 0.41 & 0.46 & 0.79 & 0.09 & 0.15 & -- \\
SEED-X~\cite{ge2024seed}              & 17B  & 0.49 & 0.97 & 0.58 & 0.26 & 0.80 & 0.19 & 0.14 & -- \\
Chameleon~\cite{team2024chameleon}    & 7B   & 0.39 & --   & --   & --   & --   & --   & --   & -- \\
Show-o~\cite{xie2025show}             & 1.3B & 0.68 & 0.98 & 0.80 & 0.66 & 0.84 & 0.31 & 0.50 & 1097.2 \\
Transfusion~\cite{zhou2025transfusion} & 8B  & 0.67 & --   & --   & --   & --   & --   & --   & -- \\
D-DiT~\cite{li2024dual}               & 2B   & 0.65 & 0.97 & 0.80 & 0.54 & 0.76 & 0.32 & 0.50 & 1124.7 \\
UniDisc~\cite{swerdlow2025unified}     & 1.4B & 0.42 & 0.92 & 0.47 & 0.15 & 0.67 & 0.13 & 0.19 & -- \\
Muddit~\cite{shi2025muddit}           & 1B   & 0.61 & 0.98 & 0.72 & 0.54 & 0.82 & 0.19 & 0.41 & 1107.4 \\
\midrule
SA (Muddit) & 1B & 0.59 & 0.95 & 0.61 & 0.63 & 0.78 & 0.17 & 0.37 & 1001.4 \\
\bottomrule
\end{tabular}
\end{table*}

\subsection{Main Results}

\noindent \textbf{Quantitative Results.}
Table~\ref{tab:main} compares our four-step distilled student with generation-only, understanding-only, and unified baselines on Muddit.
With only four sampling steps, Student Anchoring achieves $0.59$ overall on GenEval and $1001.4$ on MME.
It preserves most of the full-step teacher's capabilities across a single shared backbone.
Specifically, the student maintains strong performance on single-object generation at $0.95$ and color accuracy at $0.78$, while improving object counting from $0.54$ to $0.63$.
Across unified baselines, our four-step student also surpasses larger models such as LWM, SEED-X, and UniDisc on GenEval.
Under the same four-step budget in Table~\ref{tab:transfer}, distillation raises GenEval from $0.22$ to $0.59$ and MME from $818.7$ to $1001.4$.
In Table~\ref{tab:anchor}, Student Anchoring further outperforms an independently trained full-parameter auxiliary estimator, improving GenEval from $0.55$ to $0.59$ and MME from $952.3$ to $1001.4$ with far fewer auxiliary parameters.

\begin{figure*}[t]
\centering
\includegraphics[width=0.98\textwidth]{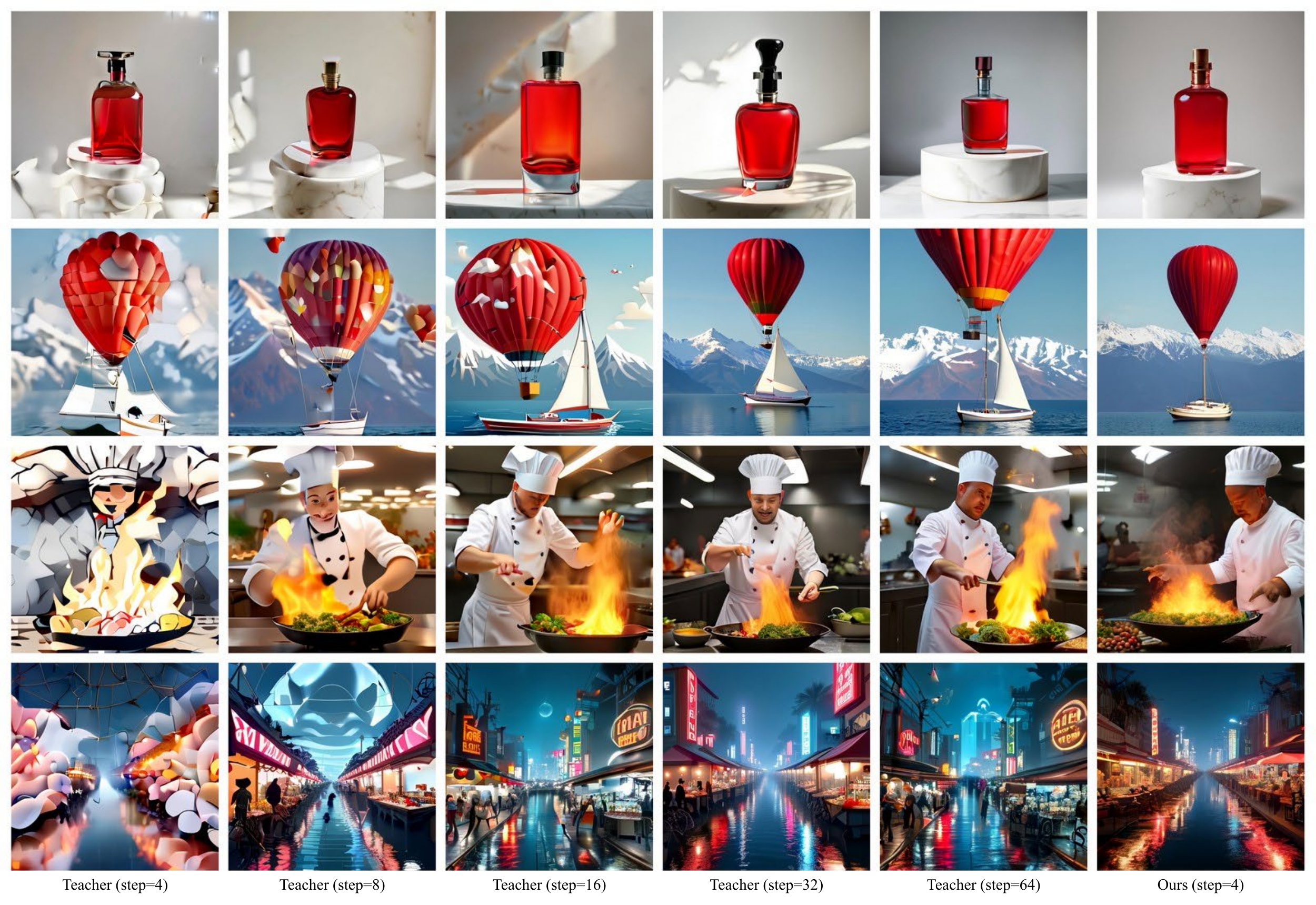}
\caption{Qualitative comparison on Muddit using the same prompts. Columns show the teacher at 4, 8, 16, 32, and 64 steps, followed by our four-step student. Our four-step student produces markedly more coherent objects and scene layouts than the four-step teacher.}
\label{fig:main_vis}
\end{figure*}

\noindent \textbf{Qualitative Results.}
Figure~\ref{fig:main_vis} compares our four-step student against the teacher sampled at $4$, $8$, $16$, $32$, and $64$ steps on identical prompts.
At four steps, the undistilled teacher suffers from severe structural artifacts.
It produces a fragmented hot-air balloon, blurry boundaries around the chef and pan, and a chaotic night-market street.
Under the same four-step budget, our student generates a clean, intact balloon silhouette and sharp foreground-background separation around the chef.
It also organizes the night market into recognizable rows of stalls along the canal.
While fine textures and exact viewpoints naturally vary from the 64-step teacher, the four-step student faithfully recovers the main objects and overall scene composition.
Figure~\ref{fig:distill_k} also shows samples from students separately distilled and evaluated at $2$, $4$, and $8$ steps.

\subsection{Ablations and Analysis}
\label{sec:exploratory_analysis}

\noindent \textbf{Effect of Student Anchoring.}
Table~\ref{tab:anchor} isolates the impact of the auxiliary reference and parameterization on Muddit.
With the same rank-64 LoRA adapter, switching from a frozen teacher anchor to Student Anchoring improves GenEval from $0.58$ to $0.59$ and boosts MME from $927.0$ to $1001.4$.
Refreshing the reference from the evolving student yields a substantial $74.4$-point gain in visual understanding.
Furthermore, Student Anchoring outperforms a teacher-initialized full-parameter auxiliary estimator on both metrics, raising GenEval from $0.55$ to $0.59$ and MME from $952.3$ to $1001.4$.
Tracking the evolving student reference is therefore more effective than simply scaling up auxiliary parameter capacity.

\noindent \textbf{Training Cost.}
Compared with the full-parameter auxiliary, Student Anchoring reduces trainable auxiliary parameters by $98.4\%$ and peak GPU memory by $25.9\%$, with only a modest reduction in mean time per update pair, as shown in Table~\ref{tab:training_cost}.

\begin{table}[t]
\caption{Training cost on Muddit using 8 GPUs with a batch size of 8 per GPU. Each update pair comprises one student and one auxiliary update. Peak VRAM is the allocated memory per GPU. Time excludes data loading and reports mean $\pm$ standard deviation over three runs with an equal mixture of T2I and I2T updates.}
\label{tab:training_cost}
\centering
\small
\begin{tabular}{lccc}
\toprule
Auxiliary & Trainable params (M) & Peak VRAM (GB) & Time/pair (s) \\
\midrule
Full-parameter        & 1057.67 & 56.17 & $0.876 \pm 0.022$ \\
Student-anchored LoRA & 16.65   & 41.63 & $0.833 \pm 0.016$ \\
\bottomrule
\end{tabular}
\end{table}

\begin{figure}[t]
       \centering
       \begin{subfigure}[t]{0.47\linewidth}
              \centering
              \includegraphics[width=\linewidth]{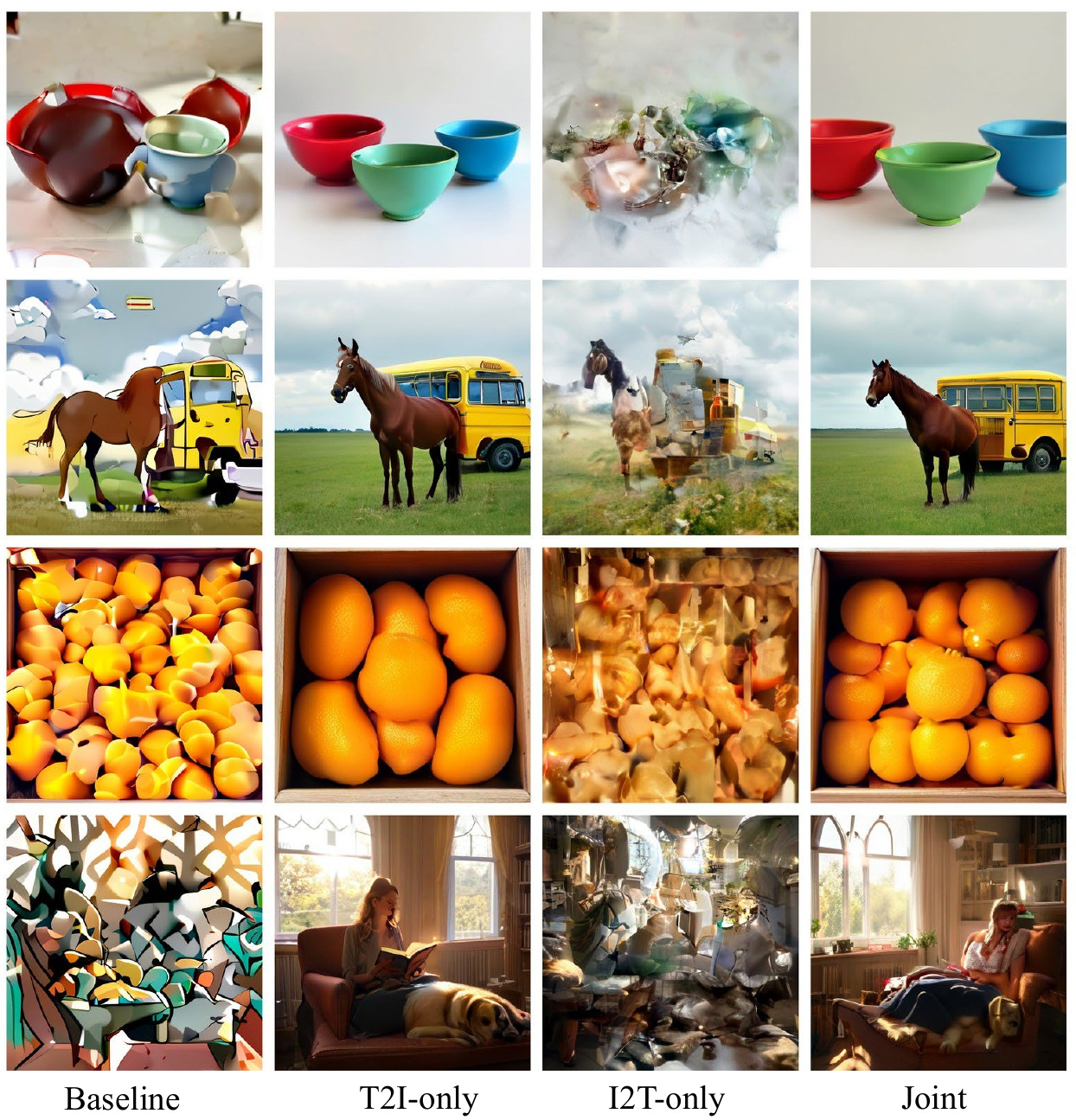}
              \caption{Four-step generations on identical prompts across the undistilled baseline, T2I-only, I2T-only, and joint distillation. I2T-only training degrades generation, whereas T2I-only and joint distillation preserve coherent objects and scenes.}
              \label{fig:t2i_transfer}
       \end{subfigure}
       \hfill
       \begin{subfigure}[t]{0.46\linewidth}
              \centering
              \includegraphics[width=\linewidth]{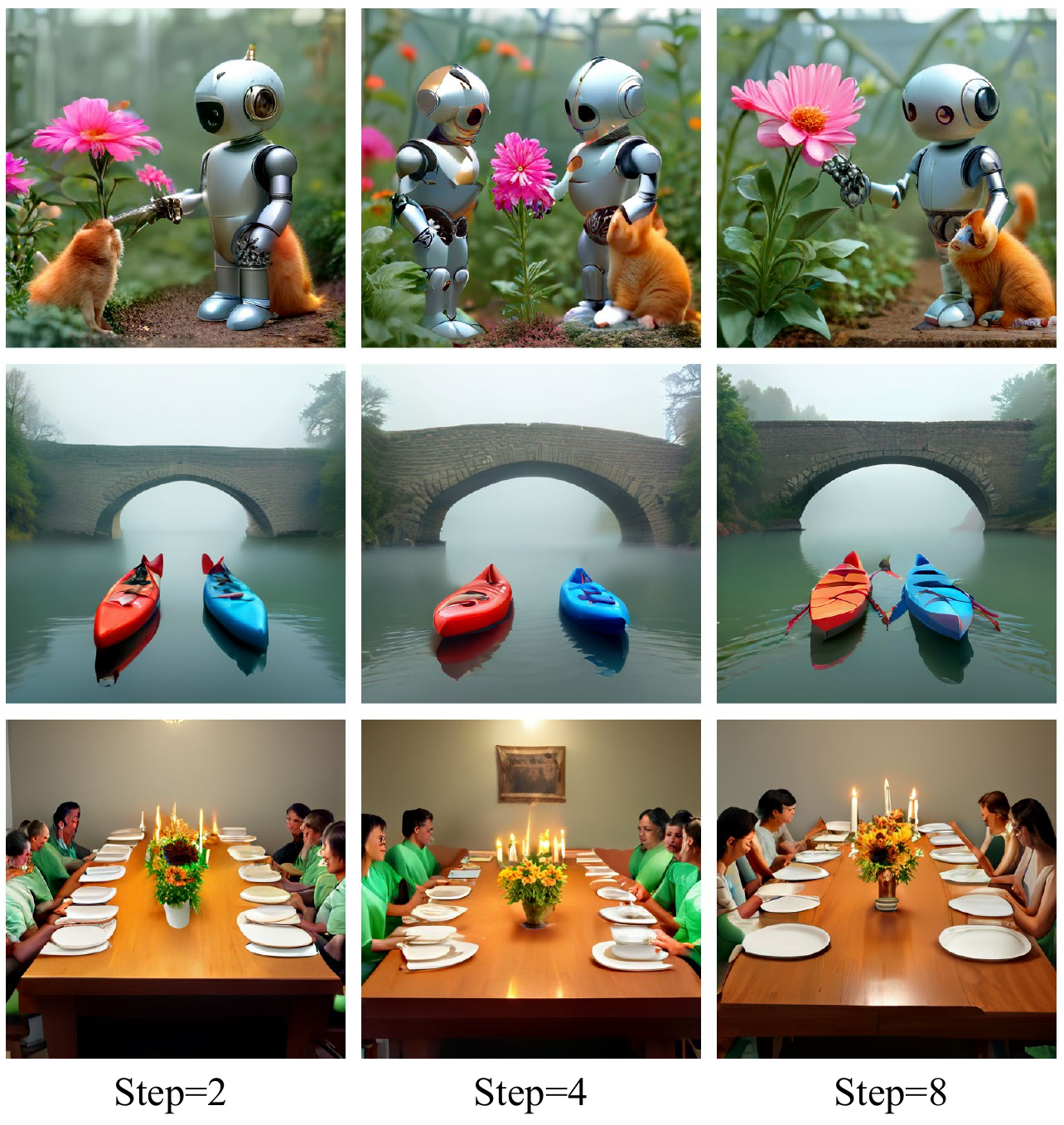}
              \caption{Generations from Muddit students distilled and evaluated at $k=2$, $4$, and $8$ steps. All three budgets produce recognizable scenes with subtle variations in counts and fine details.}
              \label{fig:distill_k}
       \end{subfigure}
       \caption{Qualitative comparisons of Muddit students across distillation tasks and sampling budgets.}
       \label{fig:muddit_qualitative}
       \end{figure}

\begin{table}[t]
\centering
\caption{Effects of auxiliary design and distillation task composition on Muddit.}
\label{tab:anchor_transfer}
\begin{subtable}[t]{0.48\linewidth}
       \centering
       \caption{Anchor choice and auxiliary parameterization after 5k updates.}
       \label{tab:anchor}
       \begin{tabular}{cccc}
              \toprule
              Anchor & LoRA & GenEval $\uparrow$ & MME $\uparrow$ \\
              \midrule
              Teacher & \checkmark & 0.58 & 927.0 \\
              Teacher &            & 0.55 & 952.3 \\
              Student & \checkmark & 0.59 & 1001.4 \\
              \bottomrule
       \end{tabular}
\end{subtable}
\hfill
\begin{subtable}[t]{0.48\linewidth}
       \centering
       \caption{Task composition. All models are evaluated with four sampling steps.}
       \label{tab:transfer}
       \begin{tabular}{lcc}
              \toprule
              Tasks & GenEval $\uparrow$ & MME $\uparrow$ \\
              \midrule
              Direct 4-step & 0.22 & 818.7 \\
              T2I only      & 0.58 & 871.4 \\
              I2T only      & 0.09 & 918.0 \\
              Joint         & 0.59 & 1001.4 \\
              \bottomrule
       \end{tabular}
\end{subtable}
\end{table}

\begin{table}[!ht]
\centering
\caption{Auxiliary fitting on Muddit.
SA and TA denote student anchoring and teacher anchoring, respectively.
Each row specifies which student generates the transitions and soft targets, while each column within a task specifies the auxiliary being evaluated.
Bold indicates the lower cross-entropy for each student and task.}
\label{tab:aux_fitting}
\smallskip
\setlength{\tabcolsep}{9pt}
\begin{tabular}{lcccc}
\toprule
\multirow{2}{*}{Student source}
& \multicolumn{2}{c}{T2I $\downarrow$}
& \multicolumn{2}{c}{I2T $\downarrow$} \\
\cmidrule(lr){2-3}\cmidrule(lr){4-5}
& SA aux. & TA aux. & SA aux. & TA aux. \\
\midrule
SA-trained student & \textbf{5.7096} & 5.7794
                   & \textbf{1.4430} & 1.4680 \\
TA-trained student & \textbf{5.8549} & 5.9225
                   & \textbf{1.4767} & 1.4903 \\
\bottomrule
\end{tabular}
\end{table}

\noindent \textbf{Auxiliary Fitting.}
We investigate whether Student Anchoring improves the accuracy of student-statistics estimation.
We compare two Muddit distillation runs with rank-64 LoRA auxiliaries, one using student anchoring (SA) and the other using teacher anchoring (TA).
At the 5k checkpoint, we freeze both auxiliaries and evaluate each against both students' predictions.

Specifically, each student generates local transitions on 512 image--caption pairs with four draws per pair.
Before each transition, the student predicts token distributions at masked positions.
After the student reveals a subset of tokens, both auxiliaries receive the same partially revealed state and predict distributions at the remaining masked positions.
We measure their cross-entropy against the student's original predictions at these positions.
As shown in Table~\ref{tab:aux_fitting}, the SA auxiliary achieves lower cross-entropy on both tasks, even when fitting predictions from the student trained with the TA auxiliary.

\begin{table}[t]
\centering
\caption{Effect of auxiliary adapter rank on Muddit.
All other training settings are fixed.}
\label{tab:rank}
\begin{tabular}{lcc}
\toprule
Rank & GenEval $\uparrow$ & MME $\uparrow$ \\
\midrule
32  & 0.58 & 1022.8 \\
64  & 0.59 & 1001.4 \\
128 & 0.57 & 1016.8 \\
\bottomrule
\end{tabular}
\end{table}

\noindent \textbf{Auxiliary Capacity.}
Table~\ref{tab:rank} evaluates different LoRA ranks for the student-anchored auxiliary estimator.
Compact adapters already deliver strong results across both benchmarks.
Rank $32$ achieves the highest MME score of $1022.8$, while rank $64$ reaches the top GenEval score of $0.59$.
Increasing the rank to $128$ yields $0.57$ on GenEval and $1016.8$ on MME, confirming that lightweight low-rank adaptation suffices to track student statistics without larger adapters.

\noindent \textbf{Cross-Task Transfer.}
Table~\ref{tab:transfer} examines how task composition during distillation affects both modalities on Muddit.
Cross-task transfer is notably asymmetric across the two directions.
Text-to-image-only distillation lifts MME from $818.7$ to $871.4$ over the undistilled four-step baseline, showing that generation training also benefits understanding.
In contrast, image-to-text-only distillation improves MME to $918.0$ but degrades GenEval from $0.22$ to $0.09$.
As shown in Figure~\ref{fig:t2i_transfer}, image-to-text-only training collapses object geometry and scene structure.
Joint distillation resolves this trade-off and achieves the best overall performance at $0.59$ GenEval and $1001.4$ MME, outperforming text-to-image-only training by $130.0$ points on MME while maintaining top generation quality.

%% file: sec/5_conclusion.tex
\section{Conclusion}
\label{sec:conclusion}

We introduced Student Anchoring for few-step distillation of unified masked diffusion models.
By pairing a continuously refreshed student reference with lightweight adaptation, our method tracks evolving student-induced statistics without optimizing a separate full-parameter network.
On Muddit, Student Anchoring outperforms full-parameter auxiliary distillation in both image generation and visual understanding, while cutting auxiliary trainable parameters by $98.4\%$ and peak GPU memory by $25.9\%$.
Our analysis further reveals asymmetric cross-task transfer between generation and understanding.
Together, these results establish student-anchored statistics estimation as an effective and scalable recipe for accelerating unified multimodal diffusion models.